\documentclass[10pt]{article}
\usepackage{arxiv}


\usepackage{graphicx} 
\usepackage[export]{adjustbox} 
\usepackage{xcolor}
\usepackage{xspace}
\usepackage{tabularx}
\usepackage{booktabs} 
\usepackage{rotating}
\usepackage{todonotes}
\usepackage{amsmath}
\usepackage{amsfonts}
\usepackage[normalem]{ulem} 

\newcommand\bmode{grayscale\xspace}
\newcommand\ceus{CEUS\xspace}
\newcommand\dice{DSC\xspace}
\newcommand\iou{IoU\xspace}
\newcommand\sfourm{UltraS4M\xspace}
\newcommand\busbra{BUSBRA\xspace}
\newcommand\birads{BI-RADS\xspace}
\newcommand\rocauc{ROC AUC\xspace}

\newcommand\bb{\textbf}
\newcommand\red{\textcolor{red}}
\newcommand\redbb[1]{\red{\bb{#1}}}

\newcommand\addref[1]{\redbb{[REF\ifx&#1&\else\ #1\fi]}}

\title{Segmentation and Classification of Breast Lesions Using Promptable Models}
\renewcommand{\shorttitle}{Promptable Segmentation and Classification of Breast Lesions}
\renewcommand{\headeright}{Preprint}
\renewcommand{\undertitle}{Preprint}  

\author{
  Florian~Delberghe \\
  Eindhoven University of Technology \\
  \And
  Simona~Turco \\
  Eindhoven University of Technology \\
  \And
  Zimei~Lin \\
  Second Affiliated Hospital \\ Zhejiang University School of Medicine \\
  \And
  Pintong~Huang \\
  Second Affiliated Hospital \\ Zhejiang University School of Medicine \\
  \And
  Massimo~Mischi \\
  Eindhoven University of Technology \\
}
\date{}

\begin{document}
\maketitle
\begin{abstract}
  \textbf{Purpose:} Automated segmentation can help reduce observer dependency
  in ultrasound acquisitions of breast lesion. This could provide more
  quantitative shape descriptors which can be used for diagnosis. As fully
  automatic models tend to generalize poorly, we evaluate instead the promptable
  ultrasound foundation model \sfourm, which segments lesions from four prompt
  points placed at the ends of a lesion's major and minor axes. This stands in
  for calipers placed on ultrasound images to measure lesion sizes.

  \textbf{Methods:} We used 179 grayscale breast
  ultrasound images, acquired at low mechanical index during contrast-enhanced
  ultrasound at a single center, with expert delineations. Generalization
  performance of the promptable model was evaluated by simulating caliper
  points from the reference delineations. Different prompts sampling
  strategies and perturbations were employed to estimate robustness. Then shape
  descriptors were extracted from the segmentations and used to classify the
  lesions as benign or malignant.

  \textbf{Results:} Zero-shot, \sfourm reached a Dice-S\o rensen score
  of 89.3\% (95\% CI, 88.4--90.2), rising to 92.4\% (95\% CI, 91.8--93.0) with
  four refinement points. Performance was robust to prompt perturbation: the
  median score stayed within inter-observer variability (82\%) at a 2~mm
  displacement. Shape features achieved an area under the receiver operating
  characteristic curve of 70\%, no different from expert delineations, but below
  \birads (82.5\%).

  \textbf{Conclusion:} Prompts simulating routine caliper placement allow a
  foundation model to segment breast lesions accurately on an unseen
  dataset, with limited user interaction. Shape features offer a fast,
  observer-independent measure of the likelihood of malignancy, but is not a
  replacement for \birads.
\end{abstract}


\section{Introduction}

Among women, breast cancer is the most frequently diagnosed cancer and one the
leading causes of cancer death, with an estimated 2.3 million new cases and
670,000 deaths in 2022 \cite{brayGlobalCancerStatistics2024}. Ultrasound plays
a central role in its diagnosis, detecting lesions missed by mammography
\cite{kolbComparisonPerformanceScreening2002,
  ohuchiSensitivitySpecificityMammography2016}, particularly in women with dense
breasts \cite{ohuchiSensitivitySpecificityMammography2016,
  bergUltrasoundPrimaryScreening2016,
  tagliaficoAdjunctScreeningTomosynthesis2016}, and guiding biopsies
\cite{acrPracticeParameterUSGuidedBreastInterventions2026}.

Breast lesions are characterized using the \birads lexicon, which describes
their shape, orientation, margin, echo pattern and posterior features, and maps
them to an assessment category that drives the decision to biopsy
\cite{newellACRBIRADSV20252025}. The characteristics of the shape and margins
of a lesion carry much of this diagnostic information, with irregular lesions
being among the most predictive of malignancy
\cite{stavrosSolidBreastNodules1995, hongBIRADSSonographyPositive2005}. These
descriptors remain qualitative, their assessment requires training, and
agreement between readers on individual descriptors and on the final category
is only fair, particularly for the intermediate \birads 4 category
\cite{lazarusBIRADSLexiconUS2006, abdullahBreastImagingReporting2009}.

Delineated lesions could help make the descriptors more quantitative, and
better resolve finer-grained details. Relying on manual delineation is however
too time-intensive for regular clinical practice and still observer dependent;
agreement between experts, measured via the Dice-S\o rensen score (\dice)
ranges between 79--81\% \cite{webbComparingDeepLearningbased2021}, showing the
largest disagreement on malignant lesions. Automated segmentation could address
both issues, provided that it generalizes well for homogeneous results across
centers.

There is a wide range of convolutional neural networks that can be used to
segment breast lesions \cite{xianAutomaticBreastUltrasound2018,
  yapAutomatedBreastUltrasound2018, gomez-floresBUSBRABreastUltrasound2024} but
the performance of fully automatic segmentation models tends to degrade
substantially when used on out of distribution samples
\cite{zhangExternallyValidatedBreast2025, yuBenchmarkingYOLOsBreast2026}. Those
models also lack a way to correct poor segmentations.

Promptable foundation models offer an attractive alternative, being trained on
large corpora of natural or domain specific images; they easily understand
contextual cues and transfer better to new, unseen data. The Segment Anything
Model (SAM) \cite{kirillovSegmentAnything2023} and its medical adaptations,
such as MedSAM \cite{maSegmentAnythingMedical2024}, or the ultrasound
foundation model UltraSam \cite{meyerUltraSamFoundationModel2025}, offer
different levels of trade-offs between task specific and general performance. A
set of points or a bounding box provides the model with the rough location of
the lesion, from which it then generates a more refined segmentation. This
still requires user interaction that is not part of the clinical workflow, and
the type of prompt affects the result \cite{meyerUltraSamFoundationModel2025}.

The \sfourm variant, proposed by Meyer \textit{et
  al.}~\cite{meyerS4M4pointsSegment2026}, prompts the model with four structured
points at the ends of the major and minor axes of the lesion. This improved
performance, at equal prompt budget, compared to a fine-tuned SAM baseline.
Those points are routinely placed in clinical practice as they are used to
measure lesion size using on-screen calipers on ultrasound systems
\cite{acrPracticeParameterDiagnosticBreastUS2026}. This avoids additional
interaction for segmentation, as the points placed during examination could be
reused as prompts at no extra cost. Reusing calipers already placed on the
acquisitions results in the same workflow as fully automatic models, with the
advantage that segmentations can be easily refined with additional points when
they are not satisfactory. This could be more relevant in the case of irregular
or non-mass lesions, which are harder to segment
\cite{meyerS4M4pointsSegment2026}.

In this study, we evaluate the publicly available ultrasound model \sfourm for
breast lesion segmentation and characterization of their shape. First, we
assess how accurately \sfourm segments breast lesions in a dataset from an
independent center of \bmode ultrasound images acquired at low mechanical index
during contrast-enhanced ultrasound
\cite{sidhuEFSUMBGuidelinesRecommendations2018,
  xiaoClinicalPracticeRecommendations2026}---a type of image absent from its
training data \cite{meyerUltraSamFoundationModel2025}. Then we quantify how
robust the model is to the placement of the prompts, and how much the prompt
budget affects the segmentation. Finally, we assess whether shape and margin
features computed from the automated segmentations discriminate malignant from
benign lesions, and how they compare to \birads scores from radiologists.

\section{Methods}
\subsection{Datasets}

The dataset used for this study contains 179 cine loops of side-by-side \bmode
and contrast-enhanced ultrasound (\ceus) images acquired at low mechanical
index (MI) during contrast-enhanced ultrasound imaging in patients with
suspected breast cancer. Acquisitions were performed at the Second Affiliated
Hospital of the Zhejiang University School of Medicine using one of three
ultrasound machines: Mindray Resona 7, Resona 9, or Resona 9 Elite. Images were
captured using a linear probe with a center frequency of 3.5~MHz and a
mechanical index of 0.09. The acquisitions partially overlap with the ones used
in Lin \textit{et al.} \cite{linImprovingUltrasoundDiagnostic2024}, (Approval
No. 2023-0427, No. 2023-191RS). More details on the cohort are described in
Table~\ref{tab:cohorts}.

\begin{table}[h]
  \centering
  \makebox[\linewidth][c]{
\begin{tabular}{llrrrrr}

  \toprule
            &           & N (\%)  \\
  \midrule
  Pathology & Benign    & 89 (53) \\
            & Malignant & 80 (47) \\
  \midrule
  BI-RADS   & 3         & 4 (2)   \\
            & 4A        & 94 (55) \\
            & 4B        & 36 (21) \\
            & 4C        & 33 (19) \\
            & 5         & 3 (2)   \\
  \bottomrule
\end{tabular}
}
  \caption{Pathology and \birads score distribution of the patients in the study.}
  \label{tab:cohorts}
\end{table}

During offline review, an experienced radiologist delineated the lesions to be
used as the reference segmentation. This was done using a \bmode ultrasound
frame close to the peak enhancement of the contrast agent, as this provides the
preferred cross-section, and avoids movements to realign the lesion at the
start of the acquisition. The four caliper points used to prompt the
segmentation model were not provided, their location is instead simulated.

For reasons unrelated to segmentation, 10 patients are held out of the
classification task; one because the finding of phyllodes tumor is deemed
inconclusive \cite{donatoPhyllodesTumorsBreast2025} and nine without pathology
results.

\subsection{Data processing}
\subsubsection{Prompt points generation}
In clinical practice, breast lesions are measured by placing calipers along the
different axes of the lesions \cite{hooleyBreastUltrasonographyState2013}. For
our dataset, only the expert lesion delineation in 2D is available, therefore
the location of the calipers along the major and minor lesions axes is
simulated.

\begin{figure}[h]
  \centering
  \includegraphics[width=.9\textwidth]{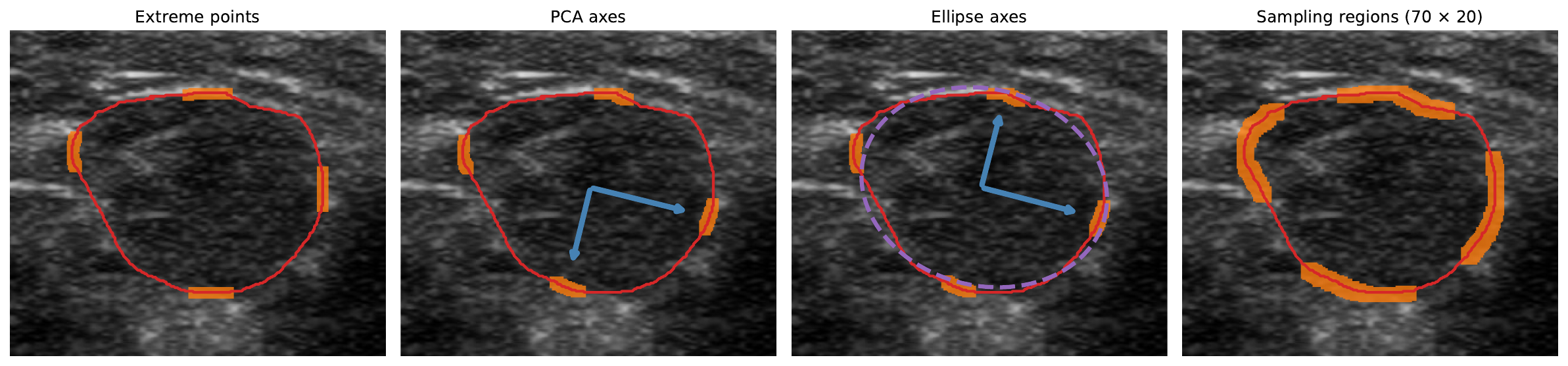}
  \caption{
    Example regions for different prompts sampling strategies used as input to
    \sfourm. Prompt points are sampled in the orange region around the red
    reference lesion delineation. Left to right: the sampling regions from extreme
    points, PCA (principal component analysis) prompt points, and ellipse (dotted
    line) prompt points. The right-most image shows the dilated sampling regions
    for the robustness estimation.
  }
  \label{fig:prompt_sampling_strategies}
\end{figure}

The publicly available code for \sfourm provides two methods to compute the
axes at whose ends the four prompt points are sampled. These are shown in
Figure~\ref{fig:prompt_sampling_strategies}. The vertical and horizontal axes
of the image can be used to sample what are dubbed extreme prompt points.
Alternatively, the principal component vectors from the lesion mask can be
used, these are referred to as PCA (principal component analysis) derived
prompt points.

Inspired by the wide use of ellipses to measure lesions in medical imaging
\cite{terrisDeterminationProstateVolume1991,
  kothariABCsMeasuringIntracerebral1996}, we propose an alternative (shown in
Figure~\ref{fig:prompt_sampling_strategies}) that uses the major and minor axes
of the ellipse that best fits \cite{fitzgibbonDirectLeastSquare1999} the
manually delineation of the lesion. Those prompts are named ellipse prompt
points.

Rather than placing the prompt points where the major and minor axes of the
lesion intersect its delineation, a small region around each axis intersection
is used to sample the prompt points. The method to produce the sampling region
from a section of manual delineation at the end of the lesion axes is described
in the original \sfourm study \cite{meyerS4M4pointsSegment2026}.

\subsubsection{Robustness}
Similar to difference between observer in segmentations, the caliper points are
also expected to be in different locations depending on who annotates the
images. As the prompt points must be simulated from the expert delineation, we
can evaluate what effects different prompt locations have on the automated
segmentation.

The default prompt sampling region, is obtained by dilating a section of the
delineation with a 10$\times$10 pixels structural element. To evaluate the
model's robustness to perturbations of the prompts we instead dilate the
section of delineation by a structural elements of 70$\times$20 pixels.
Examples of both dilations are shown in
Figure~\ref{fig:prompt_sampling_strategies}. Segmentation inference is repeated
100 times with prompt points uniformly sampled in those larger regions. We
report the distribution of \dice of those repeat with both the mean and maximum
distance of the prompts to the mean of the delineation section before dilation.

The rectangular structural elements are chose to be longer in the direction
tangent to the lesion boundary compared to the normal direction. This is
because the caliper points always lay on the boundary but their location along
it can be subject to operator preference.

\subsubsection{Refinement strategies}
To refine segmentations, \sfourm can use additional, corrective, prompt points
as inputs. Those points can be either positive, indicating a location that
should be included in the segmentation mask or negative for a location that
should not be in the segmentation mask. While those refinement prompts are
intended to be placed by users to correct predicted segmentetations the
location of those points will be simulated in this study.

In the original study, the points are sampled in the areas where the reference
and predicted segmentations diverge, with the corresponding positive or
negative class. We propose to instead refine the segmentation using only
positive points located on the lesion border. This makes user interaction
easier as lesions can be refined by adding points without having to first
interact with a menu to select the point's class. Those refinement points will
be sampled along the border of the lesion, furthest from the prompts already in
use to make additional refinement prompts more informative.

To assess whether, and how many, additional user interactions are needed to
fine-tune the segmentations, we propose to simulate user interaction with an
agent adhering to the following rules: segmentations are not refined when they
are satisfactory and additional points are not added unless they visibly
improve the segmentation. This limits diminishing returns that only serve to
overfit the reference. This is implemented by not refining lesions with a \dice
$>$90\% (compared to the reference segmentation), a threshold chosen to be
higher than inter-observer agreement
\cite{buelowInterIntraobserverVariations2015}. Refinement is stopped when
additional points increase the \dice by less than 1.5\% (approximately the half
width of the 95\% CI).

\subsection{Classification}
\subsubsection{Shape Features}
Using the automated segmentation, derived from the four ellipse prompts, we can
compute finer-grained, observer independent, shape-derived features. First, the
area of the segmented lesion is computed followed by the convexity defect
measured as: $\delta = 1 - \frac{A_\mathrm{m}}{A_\mathrm{ch}}$. With
$A_\mathrm{m}$ the area of the segmentation mask and $A_\mathrm{ch}$ the area
of its convex hull.

Then area, height, and width of the best-fit ellipse are computed. Using the
best-fit ellipse provides a more repeatable way to estimate the dimensions of
the lesion compared to user placed (or simulated) caliper points.

\subsubsection{Classifier}
To evaluate the discriminative power of the shape features, each lesion was
classified as either benign or malignant using logistic regression taking the
five shape features as input. The use of a linear model prevents overfitting
with a small dataset and the default hyperparameters from the
\verb|scikit-learn| implementation
\cite{pedregosaScikitlearnMachineLearning2011} were used to simplify
hyperparameter selection. The classifier was trained and evaluated using 100
repeats of stratified, grouped, Monte Carlo cross-validation (9:1 train-test
split) \cite{xuMonteCarloCross2001, kohaviStudyCrossvalidationBootstrap1995}.

\subsection{Evaluation}
To evaluate the segmentations, we report the mean, over all instances, of both
\dice \cite{diceMeasuresAmountEcologic1945} and Jaccard index (\iou)
\cite{jaccardDISTRIBUTIONFLORAALPINE1912}. The largest difference between
segmentation and the reference delineation is measured using the 95\% Hausdorff
distance (HD95) \cite{hausdorffGrundzuegeMengenlehre1978}. Irregularity of the
lesions is measured from the convexity defect, used in the original \sfourm
study. A lesion's equivalent diameter is defined as $d_\mathrm{eq} = \sqrt{4
    A_\mathrm{m} / \pi} $.

The performance of the classifiers is evaluated using the area under the
receiver operating characteristic curve (\rocauc), sensitivity, and
specificity; the latter two measured at the threshold that maximizes Youden's
index \cite{youdenIndexRatingDiagnostic1950}. The classification performance of
\birads is assessed from the ROC curve created by using each score as the
detection threshold and computing the resulting sensitivity and specificity.
Confidence intervals for the \birads metrics are calculated from the same 100
validation folds used to train the classifiers. Confidence intervals for the
metrics and differences use the Nadeau-Bengio corrected standard deviation
accounting for inter-fold correlation
\cite{nadeauInferenceGeneralizationError2003}.

Because the metrics are not normally distributed, statistical comparisons are
done using Wilcoxon signed-rank test for 1-sample testing or Mann-Whitney
U-test for 2-samples testing. Multiple comparison are corrected using Holm
correction \cite{holmSimpleSequentiallyRejective1979}.

\section{Results}
\subsection{Segmentation}
\begin{figure}
  \centering
  \includegraphics[width=.9\textwidth]{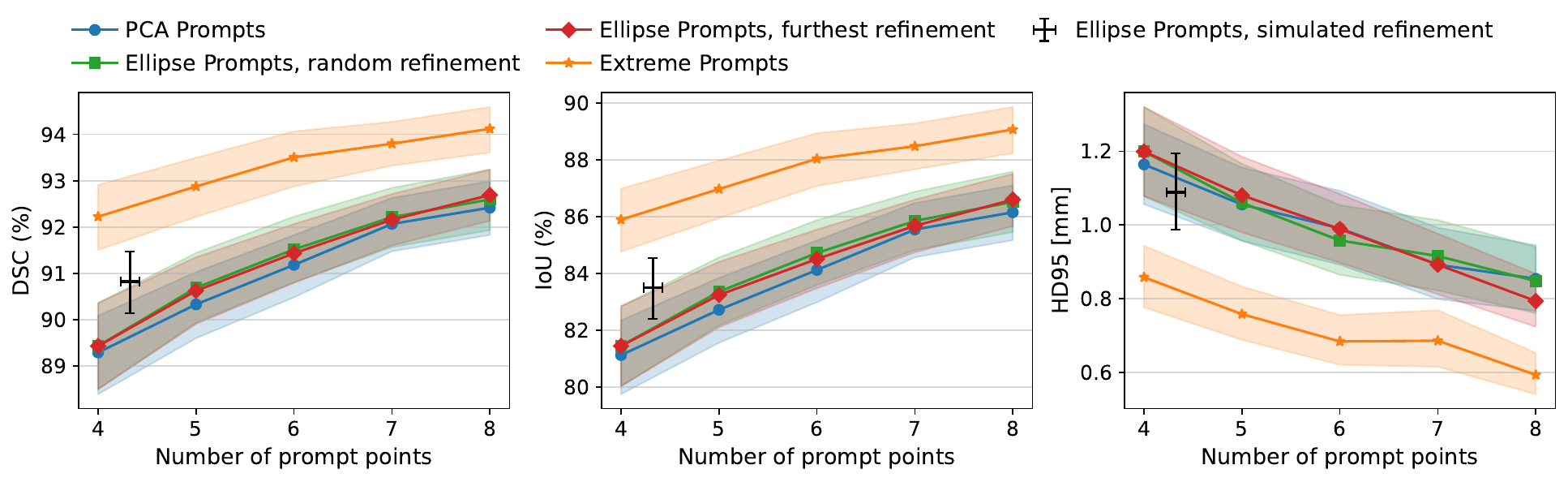}
  \caption{
    Overlap and distance metrics for segmentations using \sfourm with an increasing
    number of refinement prompts, in addition to the required four prompts points.
    Black error bars show the simulated refinement rules using on average 4.3
    prompt points per lesion. Extreme and PCA (principal component analysis)
    prompts strategies are refined with randomly sampled points, ellipse prompts
    are refined with either randomly sampled or furthest sampled points. DSC:
    Dice-S\o rensen score, IoU: intersection over union, HD95: 95\% percentile of
    the Hausdorff distance.
  }
  \label{fig:segmentation_metrics_sahzu}
\end{figure}

In zero-shot inference on the our dataset, \sfourm averaged a \dice of 89.3\%
(95\% CI, 88.4--90.2), with PCA prompt points
(Fig.~\ref{fig:segmentation_metrics_sahzu}). This increased to 92.4\% (95\% CI,
91.8--93.0) with four (randomly sampled) refinement points. Segmentation using
extreme prompt points showed the best overlap with the reference at all levels
of refinement.

\begin{figure}
  \centering
  \includegraphics[width=.9\textwidth]{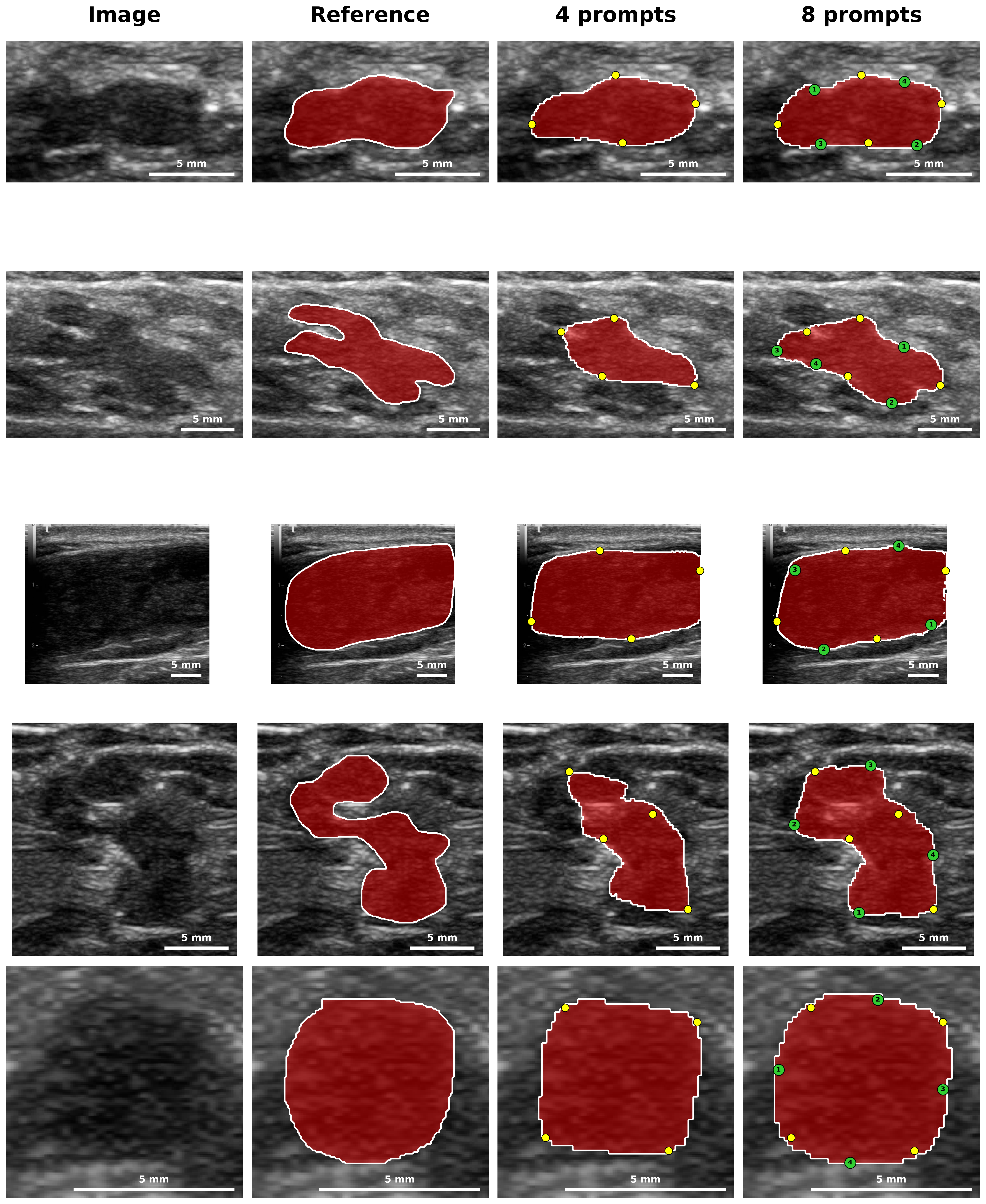}
  \caption{
    Example breast lesions (first column) and their reference
    segmentation masks (second column) compared to \sfourm segmentation with 4
    yellow prompts points (third column) and \sfourm segmentation refined with
    4 additional prompts, in green (fourth column).
  }
  \label{fig:segmentation_examples}
\end{figure}

Using ellipse prompts had little effect compared to PCA prompts
($\Delta_{\text{\dice}}$ = 0.1; 95\% CI, \textminus0.4 to 0.7). The sampling
regions for either prompt strategies are of similar size and similarly located
on the lesion border (shown by the orange regions in
Figure~\ref{fig:prompt_sampling_strategies}). The run-to-run distance between
prompt points sampled with the same strategy is 2.5 times larger than the
distance between the centroids of the ellipse and PCA prompt sampling regions.
Examples of ellipse prompts and furthest sampled refinement points are shown in
Figure~\ref{fig:segmentation_examples}.

\begin{figure}[h]
  \centering
  \includegraphics[width=.9\textwidth]{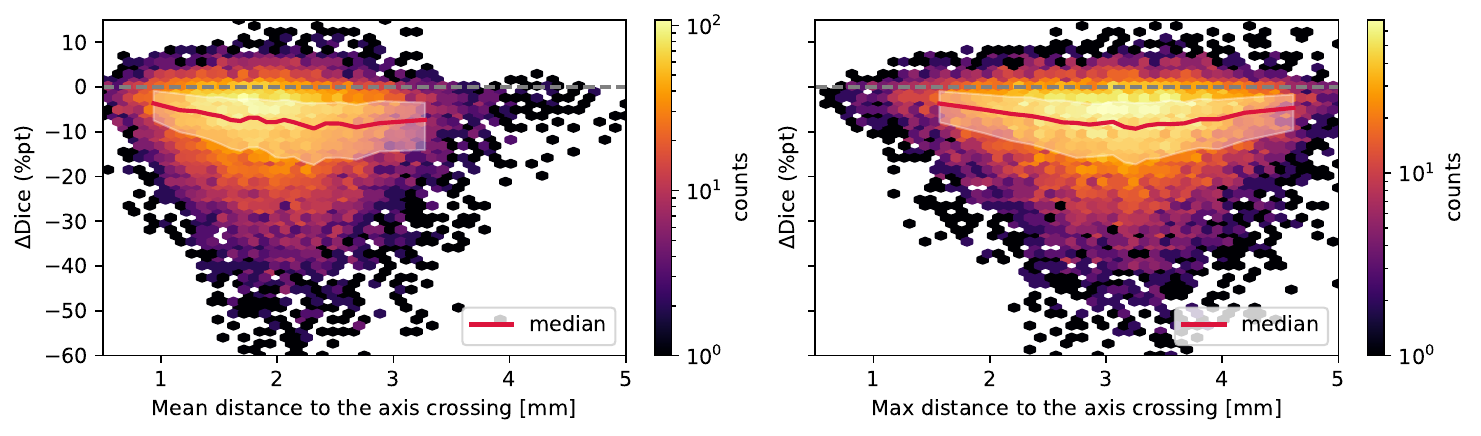}
  \caption{
    Change in \dice (Dice S\o rensen score) with respect to the mean (left) and
    maximum (right) perturbation distance of the 4 ellipse prompts points (with
    respect to the center of the undilated section of the deliniation). The color
    of each hexagonal bin represents the count of resampled prompts at a given mean
    perturbation distance and change in \dice. Median curve and interquartile range
    are computed from bins of equal counts along perturbations
  }
  \label{fig:dice_perturbation}
\end{figure}

As shown in Figure~\ref{fig:dice_perturbation}, the model was robust to
perturbations of the prompt points with \dice marginally decreasing with the
perturbation distance (Spearman $\rho$ = \textminus0.07; 95\% CI,
\textminus0.13 to \textminus0.01). At a perturbation distance of 2 mm ($>$ 5\%
of image width) the median \dice is 82\%, within inter-observer variability
\cite{webbComparingDeepLearningbased2021}.

Adding refinement points improved the overlap to the reference but there was no
difference whether those points were sampled randomly or furthest from the
already present prompts (\textit{p} = 0.68 when using 4 refiment points).
Simulated dynamic refinement improves the segmentation compared to no
refinement ($\Delta_{\text{\dice}}$ = 1.4; 95\% CI, 1.0--1.9) or one refinement
point ($\Delta_{\text{\dice}}$ = 0.5; 95\% CI, 0.0--1.0) while only requiring
0.3 points per lesion on average. Of the 179 lesions, 137 (77\%) did not need
refinement.

The irregularity of lesions, measured from the convexity defect is highly
negatively correlated with \dice (Spearman $\rho$~=~\textminus0.70), and larger
lesions, measured from their equivalent diameter, tended to be easier to
segment (Spearman $\rho$~=~0.49).

\subsection{Classification}
Features extracted from the automated segmentation showed good ability to
detect the presence of cancer, with a \rocauc of 70\% using the segmentations
from four ellipse points; shown in Table~\ref{tab:classification}. The number
of points and sampling strategy used for the segmentation had no significant
effect on the classification performance, measured from the \rocauc (\textit{p}
$\ge$ 0.05). There were also no measurable differences between the automated
and expert segmentations for classification ($\Delta_{\text{\rocauc}}$ = 1.2;
95\% CI, \textminus2.5 to 4.9). Using \birads to detect the presence of cancer
(\rocauc~=~82.5; 95\% CI, 0.77--0.89) performed better than our classifier
using only the shape features ($\Delta_{\text{\rocauc}}$ = 12.6; 95\% CI,
3.2--21.7). The optimal threshold was a \birads score $\ge$ 4B.

\begin{table}[h]
  \centering
  \makebox[\linewidth][c]{
\begin{tabular}{lccc}
  \toprule
  Segmentation                           & ROC AUC (\%)      & Sensitivity (\%)  & Specificity (\%)  \\
  \midrule
  Ellipse prompts                        & 69.9 [61.5, 78.3] & 61.6 [49.2, 74.0] & 68.0 [58.6, 77.4] \\
  Ellipse prompts + simulated refinement & 69.0 [60.5, 77.5] & 60.9 [48.3, 73.4] & 68.4 [58.3, 78.6] \\
  Ellipse prompts + 4 refinement         & 70.5 [62.1, 78.9] & 61.8 [50.1, 73.4] & 66.6 [56.8, 76.3] \\
  Reference segmentation                 & 71.1 [62.8, 79.5] & 61.0 [49.2, 72.8] & 67.1 [57.1, 77.1] \\
  BI-RADS score (radiologist)            & 82.9 [77.0, 88.5] & 75.0 [65.0, 84.5] & 86.5 [79.0, 93.4] \\
  \bottomrule
\end{tabular}
}
  \caption{
    Classification metrics with different segmentation strategies, reference
    segmentation (4th row), and using BI-RADS with 4B as the threshold (last row).
    95\% confidence intervals are calculated using the Nadeau-Bengio corrected
    standard deviation.
  }
  \label{tab:classification}
\end{table}

\section{Discussion}
In this study, we demonstrated that the \sfourm framework successfully
generalizes to an unseen dataset for breast lesion segmentation. We further
showed that while shape features extracted from these automated segmentations
are discriminative of malignancy, their diagnostic performance remains inferior
to clinical \birads assessments.

The \iou showed lower values on our dataset compared to the results on the
\busbra dataset \cite{gomez-floresBUSBRABreastUltrasound2024} in the original
study. The reported \iou is however calculated differently: mean of all the
instances in Figure~\ref{fig:segmentation_metrics_sahzu}, and mean of the class
means in the original study. In addition, lower overlap metrics could be caused
by domain shift: scanners, annotators, and distribution of pathologies are
different across the datasets. Images in our dataset are acquired at low MI
during contrast-enhanced imaging; examples of this modality are not present in
the US-43d compilation of datasets \cite{meyerUltraSamFoundationModel2025} used
to train the model. The reported \dice scores on our dataset remain higher than
operator agreement for breast lesion segmentation on ultrasound images
\cite{webbComparingDeepLearningbased2021}.

As in the original publication, the extreme prompts performed best. However,
their location does not match that of the caliper points added during
examination (unless lesions are aligned with the skin). This type of prompt
must therefore be added later. PCA and ellipse prompts more closely match the
location of calipers already present in the acquisitions, and simulate their
reuse, therefore requiring no additonal interaction, which is more valuable in
a busy clinical setting.

Refinement points increased the overlap to the reference segmentation and
decreased the largest error between the reference and predicted delineations,
measured from the HD95. Randomly and furthest sampled refinement points
performed similarly, showing that the same refinement benefit can be achieved
with fewer user interactions. Our simulation of user refinement showed that the
\dice could be increased more efficiently, with fewer points, if segmentations
were only refined when there was a poor overlap with the lesion and adding
points showed a noticeable improvement. The use of the reference segmentation
to estimate those criteria is an obvious limit to this approach and further
research should be conducted to verify these findings and fine-tune the
criteria with human operators.

The use of ellipses instead of PCA to sample the prompt points only had a small
effect on the overlap with the reference segmentation. This is explained by the
small distance between the candidate prompt regions compared to the run-to-run
distance between randomly sampled prompts, demonstrating that the model
generalizes well under small perturbations. With perturbations of 2 mm ($>$ 5\%
of the mean image width), the median \dice remained within the inter-observer
margin for breast lesion segmentation on ultrasound images
\cite{webbComparingDeepLearningbased2021}.

The lower performance on more irregular lesions, also present in the original
study, could be due to the auxiliary loss during training that biases \sfourm
toward convex lesions, or regression to the mean as oval is the most common
lesion shape \cite{hongBIRADSSonographyPositive2005}. This could limit
classification performance as the less regular lesions, which are more likely
to be cancerous, are harder to segment.

On the classification task, we found that \sfourm segmentations were able to
discriminate between benign and malignant lesions. The findings that the prompt
sampling and refinement strategies had no effect on the classification, and
that it reached performance no different to that of the reference segmentations
(Table~\ref{tab:classification}), increase confidence that operator dependency
can be reduced. The performance remains below what can be achieved using
\birads scores, likely because \birads assessment intregrates more information
such as the echogenicity of the lesion and morphological features from its
surroundings. Using the lesion shape could instead serve as a fast and observer
independent auxiliary metric. This could be used by less experienced
sonographers or to improve throughput at triage.

The results in this study remain limited by the use of a small dataset, from a
single center and a single annotator. Another limitation is the use of an
oracle method that uses the reference segmentation when deciding to refine a
segmentation. While this provides an indication, we do not know how closely
this reflects human behavior.

\sfourm has promising uses for fast and accurate segmentation of breast
lesions, either for user-independent segmentation of lesions or teaching
purposes. The discriminative value of the obtained segmentations is
available instantly to users (around 1~s for the segmentation, feature
computation, and classification), which could provide indications toward a
diagnosis faster than \birads assessment.

\section{Conclusion}
In this study, we demonstrated that prompt-based foundation models can reliably
generalize to an independent clinical dataset for breast ultrasound
segmentation, using four caliper-like prompt points, designed to simulate the
ones sonographers use during breast examinations. Our evaluation showed that
the pre-trained \sfourm model maintains segmentation accuracy within human
inter-observer variability even under substantial prompt perturbations, and
that selective user refinement can further improve poorly segmented cases while
limiting user interaction. Furthermore, we showed that shape features derived
from these automated segmentations performed similarly to shape features
extracted from expert delineations to detect cancerous lesions. While shape
descriptors alone remain inferior to \birads assessment, they offer a
reproducible, observer-independent auxiliary tool to support clinical
decision-making. Future prospective studies with sonographers are needed to
validate workflow usability and establish optimal criteria for interactive
refinement.

\clearpage

\clearpage
\bibliographystyle{vancouver}
\bibliography{breast_seg_paper}

@article{abdullahBreastImagingReporting2009,
  title = {Breast {{Imaging Reporting}} and {{Data System Lexicon}} for {{US}}: {{Interobserver Agreement}} for {{Assessment}} of {{Breast Masses}}},
  shorttitle = {Breast {{Imaging Reporting}} and {{Data System Lexicon}} for {{US}}},
  author = {Abdullah, Nouf and Mesurolle, Beno{\^i}t and {El-Khoury}, Mona and Kao, Ellen},
  year = 2009,
  month = sep,
  journal = {Radiology},
  volume = {252},
  number = {3},
  pages = {665--672},
  issn = {0033-8419, 1527-1315},
  doi = {10.1148/radiol.2523080670},
  urldate = {2026-12-02},
  langid = {english}
}

@techreport{acrPracticeParameterDiagnosticBreastUS2026,
  type = {Practice {{Parameter}}},
  title = {{{ACR}} Practice Parameter for the Performance of a Diagnostic Breast Ultrasound Examination},
  author = {{American College of Radiology}},
  year = 2026,
  number = {Revised 2026 (Resolution 21)},
  address = {Reston, VA},
  institution = {American College of Radiology},
  urldate = {2026-12-02},
  langid = {english}
}

@techreport{acrPracticeParameterUSGuidedBreastInterventions2026,
  type = {Practice {{Parameter}}},
  title = {{{ACR}} Practice Parameter for the Performance of Ultrasound-Guided Percutaneous Breast Interventional Procedures},
  author = {{American College of Radiology}},
  year = 2026,
  number = {Revised 2026 (Resolution 23)},
  address = {Reston, VA},
  institution = {American College of Radiology},
  urldate = {2026-12-02},
  langid = {english}
}

@article{bergUltrasoundPrimaryScreening2016,
  title = {Ultrasound as the {{Primary Screening Test}} for {{Breast Cancer}}: {{Analysis From ACRIN}} 6666},
  shorttitle = {Ultrasound as the {{Primary Screening Test}} for {{Breast Cancer}}},
  author = {Berg, Wendie A. and Bandos, Andriy I. and Mendelson, Ellen B. and Lehrer, Daniel and Jong, Roberta A. and Pisano, Etta D.},
  year = 2016,
  month = apr,
  journal = {JNCI: Journal of the National Cancer Institute},
  volume = {108},
  number = {4},
  publisher = {Oxford Academic},
  issn = {0027-8874},
  doi = {10.1093/jnci/djv367},
  urldate = {2026-12-07},
  langid = {english},
  pmid = {26712110}
}

@article{brayGlobalCancerStatistics2024,
  title = {Global Cancer Statistics 2022: {{GLOBOCAN}} Estimates of Incidence and Mortality Worldwide for 36 Cancers in 185 Countries},
  shorttitle = {Global Cancer Statistics 2022},
  author = {Bray, Freddie and Laversanne, Mathieu and Sung, Hyuna and Ferlay, Jacques and Siegel, Rebecca L. and Soerjomataram, Isabelle and Jemal, Ahmedin},
  year = 2024,
  journal = {CA: A Cancer Journal for Clinicians},
  volume = {74},
  number = {3},
  pages = {229--263},
  issn = {1542-4863},
  doi = {10.3322/caac.21834},
  urldate = {2025-12-17},
  copyright = {\copyright{} 2024 The Authors. CA: A Cancer Journal for Clinicians published by Wiley Periodicals LLC on behalf of American Cancer Society.},
  langid = {english}
}

@inproceedings{buelowInterIntraobserverVariations2015,
  title = {Inter- and Intra-Observer Variations in the Delineation of Lesions in Mammograms},
  booktitle = {Medical {{Imaging}} 2015: {{Image Perception}}, {{Observer Performance}}, and {{Technology Assessment}}},
  author = {Buelow, Thomas and Heese, Harald S. and Grewer, Ruediger and Kutra, Dominik and Wiemker, Rafael},
  year = 2015,
  month = mar,
  volume = {9416},
  pages = {7},
  publisher = {SPIE},
  doi = {10.1117/12.2077516},
  urldate = {2026-10-20},
  langid = {english}
}

@article{diceMeasuresAmountEcologic1945,
  title = {Measures of the {{Amount}} of {{Ecologic Association Between Species}}},
  author = {Dice, Lee R.},
  year = 1945,
  journal = {Ecology},
  volume = {26},
  number = {3},
  pages = {297--302},
  issn = {1939-9170},
  doi = {10.2307/1932409},
  urldate = {2026-11-03},
  copyright = {\copyright{} 1945 by the Ecological Society of America},
  langid = {english}
}

@article{donatoPhyllodesTumorsBreast2025,
  title = {Phyllodes Tumors of the Breast: {{A}} Comprehensive Review of Diagnosis, Treatment, and Follow-Up},
  shorttitle = {Phyllodes Tumors of the Breast},
  author = {Donato, Aline Rocha and Goncalves, Rodrigo and Maesaka, Jonathan Yugo and Aguiar, Fernando Nalesso and Soares, Jos{\'e} Maria and Ruiz, Carlos Alberto and Filassi, Jos{\'e} Roberto and Baracat, Edmund Chada},
  year = 2025,
  month = jan,
  journal = {Clinics},
  volume = {80},
  publisher = {Elsevier},
  issn = {1807-5932},
  doi = {10.1016/j.clinsp.2025.100617},
  urldate = {2026-02-02},
  langid = {english}
}

@article{fitzgibbonDirectLeastSquare1999,
  title = {Direct Least Square Fitting of Ellipses},
  author = {Fitzgibbon, A. and Pilu, M. and Fisher, R.B.},
  year = 1999,
  month = may,
  journal = {IEEE Transactions on Pattern Analysis and Machine Intelligence},
  volume = {21},
  number = {5},
  pages = {476--480},
  publisher = {{Institute of Electrical and Electronics Engineers (IEEE)}},
  issn = {0162-8828},
  doi = {10.1109/34.765658},
  urldate = {2025-07-08},
  copyright = {https://ieeexplore.ieee.org/Xplorehelp/downloads/license-information/IEEE.html},
  langid = {english}
}

@article{gomez-floresBUSBRABreastUltrasound2024,
  title = {{{BUS-BRA}}: {{A}} Breast Ultrasound Dataset for Assessing Computer-Aided Diagnosis Systems},
  shorttitle = {{{BUS-BRA}}},
  author = {{G{\'o}mez-Flores}, Wilfrido and {Gregorio-Calas}, Maria Julia and Pereira, Wagner Coelho de Albuquerque},
  year = 2024,
  month = apr,
  journal = {Medical Physics},
  volume = {51},
  number = {4},
  pages = {3110--3123},
  publisher = {John Wiley \& Sons, Ltd},
  issn = {2473-4209},
  doi = {10.1002/mp.16812},
  urldate = {2026-10-08},
  langid = {english}
}

@book{hausdorffGrundzuegeMengenlehre1978,
  title = {{Grundz\"uge der Mengenlehre}},
  author = {Hausdorff, Felix},
  year = 1978,
  edition = {Repr. Berlin 1914},
  publisher = {Chelsea},
  address = {New York},
  isbn = {978-0-8284-0061-9},
  langid = {german}
}

@article{holmSimpleSequentiallyRejective1979,
  title = {A {{Simple Sequentially Rejective Multiple Test Procedure}}},
  author = {Holm, Sture},
  year = 1979,
  journal = {Scandinavian Journal of Statistics},
  volume = {6},
  number = {2},
  eprint = {4615733},
  eprinttype = {jstor},
  pages = {65--70},
  publisher = {[Board of the Foundation of the Scandinavian Journal of Statistics, Wiley]},
  issn = {0303-6898},
  urldate = {2026-12-02}
}

@article{hongBIRADSSonographyPositive2005,
  title = {{{BI-RADS}} for {{Sonography}}: {{Positive}} and {{Negative Predictive Values}} of {{Sonographic Features}}},
  shorttitle = {{{BI-RADS}} for {{Sonography}}},
  author = {Hong, Andrea S. and Rosen, Eric L. and Soo, Mary S. and Baker, Jay A.},
  year = 2005,
  month = apr,
  journal = {American Journal of Roentgenology},
  volume = {184},
  number = {4},
  pages = {1260--1265},
  issn = {0361-803X, 1546-3141},
  doi = {10.2214/ajr.184.4.01841260},
  urldate = {2026-11-11},
  langid = {english}
}

@article{hooleyBreastUltrasonographyState2013,
  title = {Breast {{Ultrasonography}}: {{State}} of the {{Art}}},
  shorttitle = {Breast {{Ultrasonography}}},
  author = {Hooley, Regina J. and Scoutt, Leslie M. and Philpotts, Liane E.},
  year = 2013,
  month = sep,
  journal = {Radiology},
  volume = {268},
  number = {3},
  pages = {642--659},
  issn = {0033-8419, 1527-1315},
  doi = {10.1148/radiol.13121606},
  urldate = {2026-12-08},
  langid = {english}
}

@article{jaccardDISTRIBUTIONFLORAALPINE1912,
  title = {The {{Distribution}} of {{The Flora}} in the {{Alpine Zone}}},
  author = {Jaccard, Paul},
  year = 1912,
  month = feb,
  journal = {New Phytologist},
  volume = {11},
  number = {2},
  pages = {37--50},
  issn = {0028-646X, 1469-8137},
  doi = {10.1111/j.1469-8137.1912.tb05611.x},
  urldate = {2026-11-03},
  copyright = {http://onlinelibrary.wiley.com/termsAndConditions\#vor},
  langid = {english}
}

@misc{kirillovSegmentAnything2023,
  title = {Segment {{Anything}}},
  author = {Kirillov, Alexander and Mintun, Eric and Ravi, Nikhila and Mao, Hanzi and Rolland, Chloe and Gustafson, Laura and Xiao, Tete and Whitehead, Spencer and Berg, Alexander C. and Lo, Wan-Yen and Doll{\'a}r, Piotr and Girshick, Ross},
  year = 2023,
  month = apr,
  number = {arXiv:2304.02643},
  eprint = {2304.02643},
  primaryclass = {cs},
  publisher = {arXiv},
  doi = {10.48550/arXiv.2304.02643},
  urldate = {2025-02-25},
  archiveprefix = {arXiv}
}

@inproceedings{kohaviStudyCrossvalidationBootstrap1995,
  title = {A Study of Cross-Validation and Bootstrap for Accuracy Estimation and Model Selection},
  booktitle = {Proceedings of the 14th International Joint Conference on {{Artificial}} Intelligence - {{Volume}} 2},
  author = {Kohavi, Ron},
  year = 1995,
  month = aug,
  series = {{{IJCAI}}'95},
  pages = {1137--1143},
  publisher = {Morgan Kaufmann Publishers Inc.},
  address = {San Francisco, CA, USA},
  urldate = {2026-12-20},
  isbn = {978-1-55860-363-9}
}

@article{kolbComparisonPerformanceScreening2002,
  title = {Comparison of the {{Performance}} of {{Screening Mammography}}, {{Physical Examination}}, and {{Breast US}} and {{Evaluation}} of {{Factors}} That {{Influence Them}}: {{An Analysis}} of 27,825 {{Patient Evaluations}}},
  shorttitle = {Comparison of the {{Performance}} of {{Screening Mammography}}, {{Physical Examination}}, and {{Breast US}} and {{Evaluation}} of {{Factors}} That {{Influence Them}}},
  author = {Kolb, Thomas M. and Lichy, Jacob and Newhouse, Jeffrey H.},
  year = 2002,
  month = oct,
  journal = {Radiology},
  volume = {225},
  number = {1},
  pages = {165--175},
  issn = {0033-8419, 1527-1315},
  doi = {10.1148/radiol.2251011667},
  urldate = {2026-12-02},
  langid = {english}
}

@article{kothariABCsMeasuringIntracerebral1996,
  title = {The {{ABCs}} of {{Measuring Intracerebral Hemorrhage Volumes}}},
  author = {Kothari, Rashmi U. and Brott, Thomas and Broderick, Joseph P. and Barsan, William G. and Sauerbeck, Laura R. and Zuccarello, Mario and Khoury, Jane},
  year = 1996,
  month = aug,
  journal = {Stroke},
  volume = {27},
  number = {8},
  pages = {1304--1305},
  issn = {0039-2499, 1524-4628},
  doi = {10.1161/01.STR.27.8.1304},
  urldate = {2026-12-07},
  langid = {english}
}

@article{lazarusBIRADSLexiconUS2006,
  title = {{{BI-RADS}} Lexicon for {{US}} and Mammography: Interobserver Variability and Positive Predictive Value},
  shorttitle = {{{BI-RADS}} Lexicon for {{US}} and Mammography},
  author = {Lazarus, Elizabeth and Mainiero, Martha B. and Schepps, Barbara and Koelliker, Susan L. and Livingston, Linda S.},
  year = 2006,
  month = may,
  journal = {Radiology},
  volume = {239},
  number = {2},
  pages = {385--391},
  issn = {0033-8419},
  doi = {10.1148/radiol.2392042127},
  langid = {english},
  pmid = {16569780}
}

@article{linImprovingUltrasoundDiagnostic2024,
  title = {Improving Ultrasound Diagnostic {{Precision}} for Breast Cancer and Adenosis with Modality-Specific Enhancement ({{MSE}}) - {{Breast Net}}},
  author = {Lin, Zimei and Chen, Libin and Wang, Yunzhong and Zhang, Tao and Huang, Pintong},
  year = 2024,
  month = aug,
  journal = {Cancer Letters},
  volume = {596},
  pages = {216977},
  issn = {1872-7980},
  doi = {10.1016/j.canlet.2024.216977},
  langid = {english},
  pmid = {38795759}
}

@article{maSegmentAnythingMedical2024,
  title = {Segment Anything in Medical Images},
  author = {Ma, Jun and He, Yuting and Li, Feifei and Han, Lin and You, Chenyu and Wang, Bo},
  year = 2024,
  month = jan,
  journal = {Nature Communications},
  volume = {15},
  number = {1},
  pages = {654},
  publisher = {Nature Publishing Group},
  issn = {2041-1723},
  doi = {10.1038/s41467-024-44824-z},
  urldate = {2025-02-25},
  copyright = {2024 The Author(s)},
  langid = {english}
}

@article{meyerS4M4pointsSegment2026,
  title = {{{S4M}}: 4-Points to {{Segment Anything}}},
  shorttitle = {{{S4M}}},
  author = {Meyer, Adrien and Arboit, Lorenzo and Massimiani, Giuseppe and Yin, Shih-Min and Mutter, Didier and Padoy, Nicolas},
  year = 2026,
  month = may,
  journal = {International Journal of Computer Assisted Radiology and Surgery},
  eprint = {2503.05534},
  primaryclass = {cs.CV},
  issn = {1861-6429},
  doi = {10.1007/s11548-026-03689-x},
  urldate = {2026-08-04},
  archiveprefix = {arXiv},
  langid = {english}
}

@article{meyerUltraSamFoundationModel2025,
  title = {{{UltraSam}}: {{A Foundation Model}} for {{Ultrasound}} Using {{Large Open-Access Segmentation Datasets}}},
  shorttitle = {{{UltraSam}}},
  author = {Meyer, Adrien and Murali, Aditya and Zarin, Farahdiba and Mutter, Didier and Padoy, Nicolas},
  year = 2025,
  month = sep,
  journal = {International Journal of Computer Assisted Radiology and Surgery},
  volume = {21},
  number = {1},
  eprint = {2411.16222},
  primaryclass = {eess.IV},
  pages = {93--102},
  issn = {1861-6429},
  doi = {10.1007/s11548-025-03517-8},
  urldate = {2026-07-07},
  archiveprefix = {arXiv}
}

@article{nadeauInferenceGeneralizationError2003,
  title = {Inference for the {{Generalization Error}}},
  author = {Nadeau, Claude and Bengio, Yoshua},
  year = 2003,
  month = sep,
  journal = {Machine Learning},
  volume = {52},
  number = {3},
  pages = {239--281},
  issn = {1573-0565},
  doi = {10.1023/A:1024068626366},
  urldate = {2026-09-29},
  langid = {english}
}

@book{newellACRBIRADSV20252025,
  title = {{{ACR BI-RADS}}\textregistered{} V2025 {{Manual}}},
  author = {Newell, {\relax MS} and Destounis, Stamatia V and Leung, {\relax JWT} and DeMartini, {\relax WB} and Lee, {\relax CH} and Eby, {\relax PR}},
  year = 2025,
  publisher = {Reston, VA American College of Radiology}
}

@article{ohuchiSensitivitySpecificityMammography2016,
  title = {Sensitivity and Specificity of Mammography and Adjunctive Ultrasonography to Screen for Breast Cancer in the {{Japan Strategic Anti}}-Cancer {{Randomized Trial}} ({{J-START}}): A Randomised Controlled Trial},
  shorttitle = {Sensitivity and Specificity of Mammography and Adjunctive Ultrasonography to Screen for Breast Cancer in the {{Japan Strategic Anti}}-Cancer {{Randomized Trial}} ({{J-START}})},
  author = {Ohuchi, Noriaki and Suzuki, Akihiko and Sobue, Tomotaka and Kawai, Masaaki and Yamamoto, Seiichiro and Zheng, Ying-Fang and Shiono, Yoko Narikawa and Saito, Hiroshi and Kuriyama, Shinichi and Tohno, Eriko and Endo, Tokiko and Fukao, Akira and Tsuji, Ichiro and Yamaguchi, Takuhiro and Ohashi, Yasuo and Fukuda, Mamoru and Ishida, Takanori},
  year = 2016,
  month = jan,
  journal = {The Lancet},
  volume = {387},
  number = {10016},
  pages = {341--348},
  issn = {01406736},
  doi = {10.1016/S0140-6736(15)00774-6},
  urldate = {2026-12-02},
  langid = {english}
}

@article{pedregosaScikitlearnMachineLearning2011,
  title = {Scikit-Learn: {{Machine Learning}} in {{Python}}},
  shorttitle = {Scikit-Learn},
  author = {Pedregosa, Fabian and Varoquaux, Ga{\"e}l and Gramfort, Alexandre and Michel, Vincent and Thirion, Bertrand and Grisel, Olivier and Blondel, Mathieu and Prettenhofer, Peter and Weiss, Ron and Dubourg, Vincent and Vanderplas, Jake and Passos, Alexandre and Cournapeau, David and Brucher, Matthieu and Perrot, Matthieu and Duchesnay, {\'E}douard},
  year = 2011,
  journal = {Journal of Machine Learning Research},
  volume = {12},
  number = {85},
  pages = {2825--2830},
  issn = {1533-7928},
  urldate = {2025-04-10}
}

@article{sidhuEFSUMBGuidelinesRecommendations2018,
  title = {The {{EFSUMB Guidelines}} and {{Recommendations}} for the {{Clinical Practice}} of {{Contrast-Enhanced Ultrasound}} ({{CEUS}}) in {{Non-Hepatic Applications}}: {{Update}} 2017 ({{Short Version}})},
  shorttitle = {The {{EFSUMB Guidelines}} and {{Recommendations}} for the {{Clinical Practice}} of {{Contrast-Enhanced Ultrasound}} ({{CEUS}}) in {{Non-Hepatic Applications}}},
  author = {Sidhu, Paul and Cantisani, Vito and Dietrich, Christoph and Gilja, Odd and Saftoiu, Adrian and Bartels, Eva and Bertolotto, Michele and Calliada, Fabrizio and Clevert, Dirk-Andr{\'e} and Cosgrove, David and Deganello, Annamaria and D'Onofrio, Mirko and Drudi, Francesco and Freeman, Simon and Harvey, Christopher and Jenssen, Christian and Jung, Ernst-Michael and Klauser, Andrea and Lassau, Nathalie and Meloni, Maria and Leen, Edward and Nicolau, Carlos and Nolsoe, Christian and Piscaglia, Fabio and Prada, Francesco and Prosch, Helmut and Radzina, Maija and Savelli, Luca and Weskott, Hans-Peter and Wijkstra, Hessel},
  year = 2018,
  month = apr,
  journal = {Ultraschall in der Medizin - European Journal of Ultrasound},
  volume = {39},
  number = {02},
  pages = {154--180},
  issn = {0172-4614, 1438-8782},
  doi = {10.1055/s-0044-101254},
  urldate = {2026-12-02},
  langid = {english}
}

@article{stavrosSolidBreastNodules1995,
  title = {Solid Breast Nodules: Use of Sonography to Distinguish between Benign and Malignant Lesions.},
  shorttitle = {Solid Breast Nodules},
  author = {Stavros, A T and Thickman, D and Rapp, C L and Dennis, M A and Parker, S H and Sisney, G A},
  year = 1995,
  month = jul,
  journal = {Radiology},
  volume = {196},
  number = {1},
  pages = {123--134},
  publisher = {Radiological Society of North America},
  issn = {0033-8419},
  doi = {10.1148/radiology.196.1.7784555},
  urldate = {2026-11-11}
}

@article{tagliaficoAdjunctScreeningTomosynthesis2016,
  title = {Adjunct {{Screening With Tomosynthesis}} or {{Ultrasound}} in {{Women With Mammography-Negative Dense Breasts}}: {{Interim Report}} of a {{Prospective Comparative Trial}}},
  shorttitle = {Adjunct {{Screening With Tomosynthesis}} or {{Ultrasound}} in {{Women With Mammography-Negative Dense Breasts}}},
  author = {Tagliafico, Alberto S. and Calabrese, Massimo and Mariscotti, Giovanna and Durando, Manuela and Tosto, Simona and Monetti, Francesco and Airaldi, Sonia and Bignotti, Bianca and Nori, Jacopo and Bagni, Antonella and Signori, Alessio and Sormani, Maria Pia and Houssami, Nehmat},
  year = 2016,
  month = jun,
  journal = {Journal of Clinical Oncology},
  volume = {34},
  number = {16},
  pages = {1882--1888},
  issn = {0732-183X, 1527-7755},
  doi = {10.1200/JCO.2015.63.4147},
  urldate = {2026-12-07},
  langid = {english}
}

@article{terrisDeterminationProstateVolume1991,
  title = {Determination of {{Prostate Volume}} by {{Transrectal Ultrasound}}},
  author = {Terris, Martha K. and Stamey, Thomas A.},
  year = 1991,
  month = may,
  journal = {The Journal of Urology},
  volume = {145},
  number = {5},
  pages = {984--987},
  issn = {0022-5347},
  doi = {10.1016/S0022-5347(17)38508-7},
  urldate = {2026-11-03}
}

@article{webbComparingDeepLearningbased2021,
  title = {Comparing Deep Learning-Based Automatic Segmentation of Breast Masses to Expert Interobserver Variability in Ultrasound Imaging},
  author = {Webb, Jeremy M. and Adusei, Shaheeda A. and Wang, Yinong and Samreen, Naziya and Adler, Kalie and Meixner, Duane D. and Fazzio, Robert T. and Fatemi, Mostafa and Alizad, Azra},
  year = 2021,
  month = dec,
  journal = {Computers in Biology and Medicine},
  volume = {139},
  pages = {104966},
  issn = {0010-4825},
  doi = {10.1016/j.compbiomed.2021.104966},
  urldate = {2026-10-20}
}

@article{xianAutomaticBreastUltrasound2018,
  title = {Automatic Breast Ultrasound Image Segmentation: {{A}} Survey},
  shorttitle = {Automatic Breast Ultrasound Image Segmentation},
  author = {Xian, Min and Zhang, Yingtao and Cheng, H. D. and Xu, Fei and Zhang, Boyu and Ding, Jianrui},
  year = 2018,
  month = jul,
  journal = {Pattern Recognition},
  volume = {79},
  pages = {340--355},
  issn = {0031-3203},
  doi = {10.1016/j.patcog.2018.02.012},
  urldate = {2026-12-02}
}

@article{xiaoClinicalPracticeRecommendations2026,
  title = {Clinical Practice Recommendations for Breast Contrast-Enhanced Ultrasound: Consensus Statement by {{Chinese}} Association of Ultrasound in Medicine and Engineering, Superficial Organs and Peripheral Vessels Expert Panel (2025 {{Edition}})},
  shorttitle = {Clinical Practice Recommendations for Breast Contrast-Enhanced Ultrasound},
  author = {Xiao, XiaoYun and Luo, Jun and Luo, XiaoMao and Wang, ZhiLi and Zheng, YanLing and Zhou, Qi and Zhu, QingLi and Bao, LingYun and Chen, Li and Chen, Wei and Chen, Wen and Cong, ShuZhen and Dong, FengLin Dong and Fang, QinMao and Fu, ZhiYong and Hong, Hua and Hu, Qiao and Huang, XuNing and Li, Fang and Li, JinGuo Li and Li, Jing and Li, Jing and Li, Qian and Li, QuanShui and Li, TianLiang and Li, YanJiang and Li, YingJia and Li, ZhengYi and Lin, Xi and Liu, Yong and Ma, BuYun and Ma, ShuMei and Peng, Mei and Ren, JunHong and Shao, YuHong and Sui, XiuFang and Sun, HongGuang and Sun, XiaoFeng and Wang, Yan and Wang, Yong and Wu, ChangJun and Wu, XiuLan and Xiong, HuaHua and Xu, JinFeng and Xue, EnSheng and Xue, LiFang and Yan, JiPing and Zhan, WeiWei and Zhang, Sheng and Zhang, YuHong and Zhang, YuHua and Zhou, JianQiao and Zhou, XianLi and Luo, BaoMing},
  year = 2026,
  month = jun,
  journal = {Medical Ultrasonography},
  volume = {28},
  number = {2},
  pages = {226--236},
  issn = {2066-8643},
  doi = {10.11152/mu-4584},
  langid = {english},
  pmid = {41562214}
}

@article{xuMonteCarloCross2001,
  title = {Monte {{Carlo}} Cross Validation},
  author = {Xu, Qing-Song and Liang, Yi-Zeng},
  year = 2001,
  month = apr,
  journal = {Chemometrics and Intelligent Laboratory Systems},
  volume = {56},
  number = {1},
  pages = {1--11},
  issn = {01697439},
  doi = {10.1016/S0169-7439(00)00122-2},
  urldate = {2026-12-20},
  copyright = {https://www.elsevier.com/tdm/userlicense/1.0/},
  langid = {english}
}

@article{yapAutomatedBreastUltrasound2018,
  title = {Automated {{Breast Ultrasound Lesions Detection Using Convolutional Neural Networks}}},
  author = {Yap, Moi Hoon and Pons, Gerard and Mart{\'i}, Joan and Ganau, Sergi and Sent{\'i}s, Melcior and Zwiggelaar, Reyer and Davison, Adrian K. and Mart{\'i}, Robert},
  year = 2018,
  month = jul,
  journal = {IEEE Journal of Biomedical and Health Informatics},
  volume = {22},
  number = {4},
  pages = {1218--1226},
  issn = {2168-2208},
  doi = {10.1109/JBHI.2017.2731873},
  urldate = {2026-12-02}
}

@article{youdenIndexRatingDiagnostic1950,
  title = {Index for Rating Diagnostic Tests},
  author = {Youden, W. J.},
  year = 1950,
  journal = {Cancer},
  volume = {3},
  number = {1},
  pages = {32--35},
  issn = {0008-543X, 1097-0142},
  doi = {10.1002/1097-0142(1950)3:1<32::AID-CNCR2820030106>3.0.CO;2-3},
  urldate = {2025-05-14},
  copyright = {http://doi.wiley.com/10.1002/tdm\_license\_1.1},
  langid = {english}
}

@article{yuBenchmarkingYOLOsBreast2026,
  title = {Benchmarking {{YOLOs}} in Breast Ultrasound Lesion Segmentation},
  author = {Yu, Shaode and Huang, Ming and Chen, Enqi and Zhu, Bing and Liang, Xiaokun and Xie, Yaoqin},
  year = 2026,
  month = jul,
  journal = {Quantitative Imaging in Medicine and Surgery},
  volume = {16},
  number = {7},
  pages = {574},
  issn = {2223-4292},
  doi = {10.21037/qims-2026-1-0333},
  urldate = {2026-12-02},
  pmcid = {PMC13350475},
  pmid = {42433510}
}

@misc{zhangExternallyValidatedBreast2025,
  title = {Externally {{Validated Breast Ultrasound Segmentation}} via {{Multi}}-Task {{Learning}} with {{BI-RADS-Consistent Morphological Priors}}},
  author = {Zhang, Jingru and Moradi, Saed and Saha, Ashirbani},
  year = 2025,
  month = nov,
  journal = {arXiv.org},
  urldate = {2026-12-02},
  howpublished = {https://arxiv.org/abs/2511.15968v2},
  langid = {english}
}

\end{document}